%% file: gtrex.tex
\documentclass[conference]{IEEEtran}
\IEEEoverridecommandlockouts

\usepackage[T1]{fontenc}
\usepackage{cite}
\usepackage{amsmath,amssymb}
\usepackage{graphicx}
\usepackage{booktabs}
\usepackage{array}
\usepackage{textcomp}
\usepackage{xcolor}
\usepackage{url}
\usepackage{tikz}
\usetikzlibrary{positioning,arrows.meta,calc,shapes.geometric}
\definecolor{tealfill}{HTML}{E1F5EE}\definecolor{tealline}{HTML}{0F6E56}\definecolor{tealtext}{HTML}{085041}
\definecolor{coralfill}{HTML}{FAECE7}\definecolor{coralline}{HTML}{993C1D}\definecolor{coraltext}{HTML}{712B13}
\definecolor{grayfill}{HTML}{F1EFE8}\definecolor{grayline}{HTML}{5F5E5A}\definecolor{graytext}{HTML}{444441}
\tikzset{
  gbase/.style={rounded corners=2pt, align=center, inner xsep=3pt, inner ysep=3pt,
    minimum height=9.5mm, font=\footnotesize,
    execute at begin node={\hyphenpenalty=10000\exhyphenpenalty=10000\relax}},
  ggtrex/.style={gbase, fill=tealfill, draw=tealline, line width=1.1pt, text=tealtext},
  gllm/.style={gbase, fill=coralfill, draw=coralline, line width=0.6pt,
    dash pattern=on 2.2pt off 1.4pt, text=coraltext},
  gother/.style={gbase, fill=grayfill, draw=grayline, line width=0.4pt, text=graytext},
  garr/.style={-{Stealth[length=1.8mm]}, line width=0.5pt, draw=black!65},
  glab/.style={font=\scriptsize, text=black!65},
  gkey/.style={minimum width=3.2mm, minimum height=2.6mm, inner sep=0pt, rounded corners=1pt},
  ggold/.style={gbase, fill=goldfill, draw=goldline, line width=0.6pt, text=goldtext},
  gtiny/.style={font=\tiny, text=black!65},
  gdec/.style={diamond, aspect=2.4, draw=tealline, fill=tealfill, line width=0.8pt, text=tealtext,
    font=\scriptsize, align=center, inner sep=0.5pt},
}
\definecolor{goldfill}{HTML}{FBF3DA}\definecolor{goldline}{HTML}{8A6A12}\definecolor{goldtext}{HTML}{5C4608}
\definecolor{okgreen}{HTML}{0F6E56}\definecolor{badred}{HTML}{B3261E}

\newcommand{\udag}{\textsuperscript{\fontsize{6.6}{7}\selectfont\textdagger}}
\usepackage[hidelinks]{hyperref}
\hypersetup{pdftitle={gTrex: Making LLM Extractions Auditable. Compliance-Grade Provenance with Five Levels of Grounding and Guarded Repair},
  pdfauthor={A. Orhun Gun and Pierre Jinghong Liang}}

\newcommand{\gtrex}{gTrex}
\newcommand{\code}[1]{\texttt{\small #1}}
\newcommand{\q}[1]{``\textsf{\small #1}''}

\usepackage{eso-pic}
\newcommand{\arxivnotice}{\AddToShipoutPictureFG*{%
  \AtPageLowerLeft{\put(\LenToUnit{0.5\paperwidth},\LenToUnit{0.32in}){%
    \makebox[0pt]{\parbox{\textwidth}{\centering\scriptsize \copyright\ 2026 IEEE. Personal use of this material is permitted. Permission from IEEE must be obtained for all other uses, in any current or future media, including reprinting/republishing this material for advertising or promotional purposes, creating new collective works, for resale or redistribution to servers or lists, or reuse of any copyrighted component of this work in other works.}}}}}}
\begin{document}
\arxivnotice
\bstctlcite{IEEEexample:BSTcontrol}

\title{gTrex: Making LLM Extractions Auditable\\[4pt]
{\LARGE Compliance-Grade Provenance with\\
Five Levels of Grounding and Guarded Repair\par}\thanks{This work was supported by the PNC Presidential Fellowship Research Award that A.~Orhun Gun holds, which funded much of the computing used here. The views expressed are our own and not necessarily those of PNC. Parts of this research ran on ORCHARD, a high-performance cloud computing cluster, and we thank Carnegie Mellon University for making it available to us.}}

\author{\IEEEauthorblockN{A. Orhun Gun}
\IEEEauthorblockA{
\textit{Accounting AI Research Lab}\\
\textit{Carnegie Mellon University}\\ Pittsburgh, PA, USA\\
orhun@cmu.edu}
\and
\IEEEauthorblockN{Pierre Jinghong Liang}
\IEEEauthorblockA{
\textit{Accounting AI Research Lab}\\
\textit{Carnegie Mellon University}\\ Pittsburgh, PA, USA\\
liangj@tepper.cmu.edu}
}

\maketitle

\input{sections/00_abstract}

\input{sections/01_intro}

\input{sections/02_problem}

\input{sections/03_design}

\input{sections/04_data}

\input{sections/05_results}

\input{sections/06_repro}

\input{sections/07_limits}

\input{sections/08_conclusion}

\bibliographystyle{IEEEtran}
\bibliography{gtrex}

\end{document}

%% file: sections/00_abstract.tex
\begin{abstract}
Grounded extraction with large language models (LLMs) requires tracing each value to its source. Although grounding is often treated as a binary property, we define five distinct levels from G0 (evidence retention) to G4 (claim support). Models often quote evidence with small deviations, and each one costs another model pass or a missed data point. \gtrex{} (Grounded Text Reconciliation for Extraction, release 1.4.9) verifies quotations on one CPU core in under a fifth of a millisecond each, and repairs near misses. It deterministically verifies G1 (containment) and G2 (location) under declared normalization policies and checks exports for missing evidence (part of G0), while leaving G3 (field support) and G4 for downstream review. We audited four SEC-filing pipelines and a ten-model study across legal, financial, patent, and news text. Depending on the policy, 37\% to 81\% of one pipeline's 186{,}539 quotations matched re-parsed filing sections. LangExtract's default highlighter located every planted meaning-changing edit; \gtrex{} and normalized substring search rejected them all. Guarded repair substituted verified source spans for most nonmatching study quotations, keeping the model's wording. Two domain experts labeled 100 random real repairs. After resolving disagreements, 93\% were not judged meaning-changing, and in 5 of the other 7, the repair restored text the model had dropped.
\end{abstract}


%% file: sections/01_intro.tex
\section{Introduction}
\label{sec:intro}
Large language models (LLMs) extract facts, figures, and claims at scale. A key question reviewers ask about these outputs is whether each value can be traced back to its source. A \emph{grounded} flag may say that a quotation matches, even when it comes from the wrong place or omits words that change the claim. In our ten-model study, a model used an ellipsis to join the lead-in to a list of debt covenants (a borrower's promises to its lenders) with a minimum interest coverage of 3.0 to 1.0. The nearest single source span gives a maximum leverage of 3.5 to 1.0. Substituting that span would change the covenant.

But why quotations? A model's explanation need not mirror how it produced its answer \cite{turpin2023unfaithful,lanham2023faithfulness,chen2025reasoning}. A quotation lets a reviewer trace a value to preserved source text \cite{pcaobas1105}. When a named person signs for the output (we call such pipelines \emph{compliance-grade}), the stakes are real: attorneys were sanctioned for citing cases that ChatGPT invented (\emph{Mata v.\ Avianca}) \cite{mata2023avianca,frcp11}, public-company officers certify their reports as required by the 2002 Sarbanes--Oxley Act \cite{sox2002}, and bank supervisors expect risk data traceable to source \cite{bcbs239,ecb2024rdarr}.

We argue that \emph{grounded} has five levels, G0--G4, a scheme we introduce (Fig.~\ref{fig:levels} and Section~\ref{sec:problem}). Retention (G0) asks whether the model's evidence remains unchanged through storage and export. \gtrex{} checks exports for missing evidence (part of G0), and under a declared normalization policy decides containment in the source (G1) and its location at stored offsets (G2). Field support (G3) and claim support (G4) need a reader or a model and are not evaluated here. We name them because a G1 or G2 pass must not be read as support for fields or the claim.

We make four contributions.
\begin{enumerate}
\item \textbf{Five grounding levels (G0--G4)} separate what a program can check mechanically from what requires semantic review (Section~\ref{sec:prov}).
\item \textbf{A catalogue of grounding failures} drawn from four research pipelines using U.S.\ securities filings and a ten-model study spanning legal, financial, patent, and news text. We also identify who should be responsible for preventing or reporting each failure (Section~\ref{sec:breaks}).
\item \textbf{Policy comparisons on fixed quotations.} We present an analysis of how the verdicts change when only the matching rules change, reporting the rates by model and domain. We also compare against a normalized substring search, examine LangExtract's source alignment \cite{langextract2025}, and report how two readers judged 100 real repairs (Section~\ref{sec:results}).
\item We present \textbf{\gtrex{}} (release 1.4.9), an open-source tool that implements a mechanical check for the presence of evidence (partial G0) and, under a declared policy, its quotation containment (G1) and location (G2). It also offers a guarded repair. A companion script exports W3C PROV. See Sections~\ref{sec:gtrex} and~\ref{sec:repro}.
\end{enumerate}

%% file: sections/02_problem.tex
\section{The Problem: Levels of Grounding}
\label{sec:prov}

\subsection{A formal statement}
\label{sec:problem}

Let $C$ be the source text shown to the model, either as a full document or a document window, represented as a string of $|C|$ Unicode code points. The prompt $p=(q,\sigma)$ contains a query $q$ and a requested output schema $\sigma$. This schema calls for a quotation, fields to be interpreted from that quotation, and an optional source location. A model $M$ returns $A^*=M(C,p)$, and the pipeline stores an output $A$. Even in the same schema, $A$ need not have the same content: the pipeline may rewrite, drop, or add extractions.

We represent the stored output as a sequence of extractions $A=(r_1,\ldots,r_N)$, with an empty sequence when $N=0$. Each extraction $r_i=(s_i,f_i,\ell_i)$ contains a quotation $s_i$ offered as evidence, interpreted fields $f_i$, and an optional character-level location $\ell_i$ in $C$. Its \emph{claim} (or assertion) is the statement it makes about $C$, expressed or implied by $f_i$. When supplied, $\ell_i=(a_i,b_i)$, with $0 \le a_i < b_i \le |C|$, identifies the claimed half-open span $C[a_i{:}b_i]$. The returned extractions and their count $N^*$ depend stochastically on $M$, $C$, $p$ and decoding settings. The stored $N$ additionally depends on the pipeline.

The key idea is an LLM-independent verifier (gTrex~\cite{gtrex2026}), a program that takes the stored output $A$ and the source $C$ and verifies deterministically whether each quotation is in the source. In our framework, verification involves a normalization policy $\pi$, which may, for example, ignore whitespace or case. Under $\pi$, the verifier writes $s_i \sqsubseteq_\pi C$ when some trimmed span $C[u{:}v]$ equals $s_i$ after $\pi$ is applied to both, and the span does not start or end inside a token ($\pi$'s boundary rule, Section~\ref{sec:gtrex}). A quotation containing no letter or digit is called \code{degenerate}: it is not checked and counts as not contained.

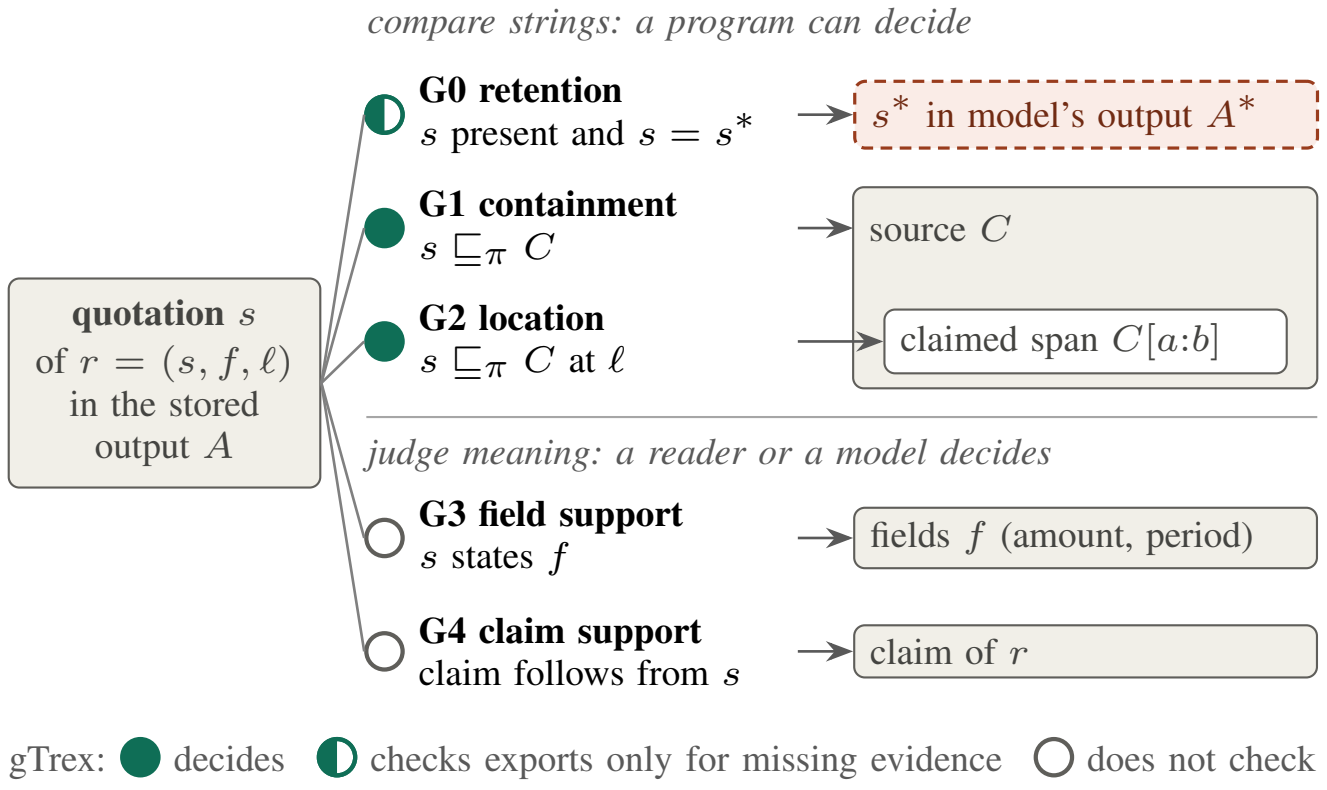
\begin{figure}[t]
\centering
\newcommand{\gsd}[1]{\scalebox{0.93}{$#1$}}%
\newcommand{\gsc}[1]{\scalebox{0.82}{$#1$}}%
\begin{tikzpicture}[x=1cm,y=1cm, font=\scriptsize,
  lvl/.style={anchor=west, align=left, text width=2.5cm, inner sep=0pt},
  obj/.style={anchor=west, rounded corners=2pt, align=left, inner xsep=3pt, inner ysep=2.5pt,
    text width=2.85cm, font=\scriptsize, fill=grayfill, draw=grayline, line width=0.4pt, text=graytext},
  fan/.style={line width=0.5pt, draw=black!50},
  zone/.style={anchor=west, inner sep=0pt, font=\scriptsize\itshape, text=black!65}]
\def\yA{0}\def\yB{-0.75}\def\yC{-1.5}\def\yD{-2.8}\def\yE{-3.55}
\def\xb{2.45}   %
\def\xl{2.67}   %
\def\xo{5.55}   %
\def\xr{8.62}   %
\def\inpi{\sqsubseteq_{\gsd{\pi}}}
\def\Astar{A^{\gsd{*}}}
\def\sstar{s^{\gsd{*}}}
\newcommand{\hball}[3]{%
  \ifcase#3
    \node[circle, draw=grayline, fill=white, line width=0.8pt, minimum size=2.4mm, inner sep=0pt] (#1) at (#2) {};
  \or
    \node[circle, draw=tealline, fill=white, line width=0.8pt, minimum size=2.4mm, inner sep=0pt] (#1) at (#2) {};
    \fill[tealline] (#2) ++(0,0.12) arc[start angle=90, end angle=270, radius=0.12] -- cycle;
    \draw[tealline, line width=0.8pt] (#2) circle[radius=0.12];
  \or
    \node[circle, draw=tealline, fill=tealline, line width=0.8pt, minimum size=2.4mm, inner sep=0pt] (#1) at (#2) {};
  \fi}
\node[zone] at (\xb-0.12,0.6) {compare strings: a program can decide};
\draw[black!35, line width=0.4pt] (\xb-0.12,-2.0) -- (\xr,-2.0);
\node[zone] at (\xb-0.12,-2.25) {judge meaning: a reader or a model decides};
\node[obj, anchor=center, text width=1.85cm, align=center, inner ysep=4pt] (s) at (0.995,-1.775)
  {\textbf{quotation} $s$\\[1pt] of $r=(s,f,\ell)$\\ in the stored\\ output $A$};
\hball{b0}{\xb,\yA}{1}
\hball{b1}{\xb,\yB}{2}
\hball{b2}{\xb,\yC}{2}
\hball{b3}{\xb,\yD}{0}
\hball{b4}{\xb,\yE}{0}
\node[lvl] (l0) at (\xl,\yA) {\textbf{G0 retention}\\ $s$ present and $s = \sstar$};
\node[lvl] (l1) at (\xl,\yB) {\textbf{G1 containment}\\ $s \inpi C$};
\node[lvl] (l2) at (\xl,\yC) {\textbf{G2 location}\\ $s \inpi C$ at $\ell$};
\node[lvl] (l3) at (\xl,\yD) {\textbf{G3 field support}\\ $s$ states $f$};
\node[lvl] (l4) at (\xl,\yE) {\textbf{G4 claim support}\\ claim follows from $s$};
\node[obj, fill=coralfill, draw=coralline, text=coraltext, dash pattern=on 2.2pt off 1.4pt, line width=0.6pt]
  (o0) at (\xo,\yA) {$\sstar$ in model's output $\Astar$};
\draw[grayline, fill=grayfill, line width=0.4pt, rounded corners=2pt]
  (\xo,\yB+0.27) rectangle (\xr,\yC-0.31);
\node[anchor=west, text=graytext, inner sep=0pt] (o1) at (\xo+0.1,\yB) {source $C$};
\node[obj, fill=white, text width=2.45cm]
  (o2) at (\xo+0.2,\yC) {claimed span $C[a{:}b]$};
\node[obj] (o3) at (\xo,\yD) {fields $f$ (amount, period)};
\node[obj] (o4) at (\xo,\yE) {claim of $r$};
\foreach \b in {b0,b1,b2,b3,b4} \draw[fan] (s.east) -- (\b.west);
\draw[garr] (l0.east) -- (o0.west);
\draw[garr] (l1.east) -- (\xo,\yB);
\draw[garr] (l2.east) -- (o2.west);
\draw[garr] (l3.east) -- (o3.west);
\draw[garr] (l4.east) -- (o4.west);
\def\yK{-4.25}
\tikzset{klab/.style={glab, anchor=west, inner sep=0pt, text height=1.55ex, text depth=0.4ex}}
\node[klab] (kg) at (s.west |- 0,\yK) {\gtrex{}:};
\hball{k2}{$(kg.east)+(0.22,0)$}{2}
\node[klab] (kt2) at ($(k2.east)+(0.08,0)$) {decides};
\hball{k1}{$(kt2.east)+(0.335,0)$}{1}
\node[klab] (kt1) at ($(k1.east)+(0.08,0)$) {checks exports only for missing evidence};
\hball{k0}{$(kt1.east)+(0.335,0)$}{0}
\node[klab] (kt0) at ($(k0.east)+(0.08,0)$) {does not check};
\end{tikzpicture}
\caption{Five grounding levels for a stored extraction $r=(s,f,\ell)$.
Under a declared normalization policy $\pi$, $s \sqsubseteq_{\gsc{\pi}} C$
means a trimmed span of $C$ matches $s$ without cutting a token. A quotation
with no letter or digit counts as not contained. For all others, \gtrex{} decides G1 and, given offsets
$\ell=(a,b)$, G2 at $C[a{:}b]$. At~G0 it checks exports only for missing
evidence. A full G0 check needs the corresponding quotation $s^{\gsc{*}}$
in $A^{\gsc{*}}$. G3 and G4 need a reader or a model. G2~$\Rightarrow$~G1. The other levels are separate checks.}
\label{fig:levels}
\end{figure}

The five levels (Fig.~\ref{fig:levels}) are predicates on $r=(s,f,\ell)$ given $(A^*, C, \pi)$. G0: $s$ is present and survived storage and export
unchanged ($s=s^*$, where $s^*$ is the corresponding quotation in $A^*$). G1: ${s \sqsubseteq_\pi C}$. G2: G1 holds with the claimed span $C[a{:}b]$ as a matching span. G3: $s$ states $f$. G4: the extraction's claim follows from $s$.
The levels do not form a strict hierarchy. G2 implies G1, but G3 or G4 can hold for a paraphrase that fails G1. Therefore, we report the checks an extraction passed. Levels say \emph{what} is checked. The \emph{tiers} of Section~\ref{sec:vocab} say \emph{how loosely} two strings are compared for G1 and G2.

The G1 grounding rate under $\pi$ is the share of the $N$ extractions in $A$ whose quotation is in $C$:
\[
g_\pi(A, C) = \frac{|\{\, i \in \{1,\ldots,N\} : s_i \sqsubseteq_\pi C \,\}|}{N} .
\]
The rate is defined for $N > 0$. An empty output has no quotation to check and is reported separately. Our tables pool many outputs: they divide all contained quotations by all quotations, so each quotation counts once.
The rate depends on $(A, C, \pi)$, not on $M$ alone (Section~\ref{sec:measure}).

\subsection{The levels in context}
\label{sec:levels}

Unqualified, ``grounded'' means G1. The scheme, its five levels, and the
labels G0--G4 are ours. Earlier work formalizes claim support
\cite{rashkin2023ais} or separates verbatim presence from claim support
\cite{zhang2026verifiable,wang2026registry},
but we know of no graded scheme that also covers retention, location, and
field support. Quigley and Maynard \cite{quigley2026audit} use the same labels for audits of symbol grounding (whether a system's tokens carry meaning). The two schemes are unrelated: ours concerns the evidence behind an extraction.

G1 and G2 locate evidence without a second model, as in database \emph{where-provenance} \cite{buneman2001why,cheney2009provenance}. A reader or a model still has to judge whether the occurrence refers to the intended company or period. Fig.~\ref{fig:pipeline} organizes the failures described in Section~\ref{sec:breaks} by pipeline stage.

\begin{figure}[t]
\centering
\begin{tikzpicture}[x=1pt,y=1pt,
  t/.style={anchor=base west, inner sep=0pt, font=\footnotesize},
  own/.style={anchor=base west, inner sep=0pt, font=\scriptsize, text=black!65},
  hd/.style={anchor=base west, inner sep=0pt, font=\scriptsize, text=black!65},
  lv/.style={anchor=base west, inner sep=0pt, font=\footnotesize\bfseries, text=tealtext},
  lg/.style={anchor=base west, inner sep=0pt, font=\footnotesize\bfseries, text=black!50},
  lvn/.style={anchor=base west, inner sep=0pt, font=\scriptsize, text=tealtext},
  tag/.style={anchor=base east, inner sep=0pt, font=\scriptsize, text=black!65},
  rr/.style={line width=0.3pt, draw=black!25}]
\def\cs#1#2#3#4#5{\node[#2] at (84,#1) {#3};\node[t] at (109,#1) {#4};\node[tag] at (252,#1) {\ref{#5}};}
\def\gn#1{{\scriptsize\color{black!65}#1}}%
\def\lit#1{{\scriptsize\textsf{#1}}}%
\node[hd] at (9,0) {stage, who should fix it};
\node[hd] at (84,0) {level};
\node[hd] at (109,0) {case};
\node[hd, anchor=base east] at (252,0) {section};
\draw[line width=0.4pt, draw=black!45] (9,-3.5) -- (252,-3.5);
\node[t] at (9,-12) {parse \& window};
\node[own] at (9,-21.5) {ingestion team};
\cs{-12}{lv}{G1}{line breaks, parser markers,}{sec:b-source}
\node[t] at (109,-21.5) {cell separators};
\draw[rr] (9,-26) -- (252,-26);
\node[t] at (9,-34) {LLM};
\node[own] at (9,-43.5) {pipeline owner};
\cs{-34}{lv}{G1}{stitched fragments, unmarked joins}{sec:b-quote}
\cs{-43.5}{lv}{G1}{small edits}{sec:b-edits}
\cs{-53}{lg}{G3}{figure not in quote or parsed text;}{sec:b-beyond}
\node[own] at (84,-62.5) {screen};
\node[t] at (109,-62.5) {pre-2025 filing gets comparison period};
\node[t] at (109,-72) {\lit{2025\_vs\_2024}, the prompt's example};
\draw[rr] (9,-76.5) -- (252,-76.5);
\node[t] at (9,-84.5) {transport \& decode};
\node[own] at (9,-94) {inference client};
\cs{-84.5}{lv}{G1}{UTF-8 bytes decoded as Latin-1}{sec:b-transport}
\draw[rr] (9,-98.5) -- (252,-98.5);
\node[t] at (9,-106.5) {repair \& store};
\node[own] at (9,-116) {pipeline owner};
\cs{-106.5}{lg}{G0}{model text rewritten;}{sec:b-pipeline}
\node[t] at (109,-116) {only the final attempt kept};
\draw[rr] (9,-120.5) -- (252,-120.5);
\node[t] at (9,-128.5) {export};
\node[own] at (9,-138) {data consumer audits};
\cs{-128.5}{lv}{G0}{no evidence column in the export}{sec:b-pipeline}
\node[lvn] at (84,-138) {partial};
\node[own] at (109,-138) {never generated or dropped later: cannot tell};
\draw[rr] (9,-142.5) -- (252,-142.5);
\node[t] at (9,-150.5) {verifier};
\node[own] at (9,-160) {whoever reports rates};
\cs{-150.5}{lv}{G1}{\lit{\$100 million} matches \lit{(\$10.0 million)}}{sec:b-equal}
\node[t] at (109,-160) {if punctuation is deleted \gn{(constructed)}};
\node[own] at (9,-173) {pipeline stores offsets,};
\node[own] at (9,-182.5) {verifier checks that span};
\cs{-173}{lv}{G2}{with repeated text, the first match}{sec:b-where}
\node[t] at (109,-182.5) {can differ from the stored location};
\draw[-{Stealth[length=1.5mm]}, line width=0.5pt, draw=black!55, dash pattern=on 2pt off 1.2pt]
  (7,-104) -- (2.5,-104) -- (2.5,-31.5) -- (7,-31.5);
\node[own, font=\scriptsize\itshape] at (5,-62.5) {retry};
\end{tikzpicture}
\caption{Where grounding can break and who should fix it (Section~\ref{sec:breaks}). Teal marks checks \gtrex{} performs. A verdict does not establish where a failure arose. At~G0, \gtrex{} checks exports only for missing evidence. The G3 row reports a string screen (Section~\ref{sec:b-beyond}).}
\label{fig:pipeline}
\end{figure}

\subsection{Related work}
\label{sec:related}

\textbf{Provenance, lineage, and validation.} W3C PROV \cite{w3cprov} records how data were produced. Workflow Run RO-Crate \cite{soiland2024rocrate} maps its terms to PROV. OpenLineage \cite{openlineage} records datasets and jobs, and MLflow \cite{zaharia2018mlflow} logs experiment runs. \gtrex{} records provenance per text span (Section~\ref{sec:manifest}). Deequ \cite{schelter2018deequ}, TFX Data Validation \cite{breck2019datavalidation} and Great Expectations \cite{greatexpectations} check table constraints, not quotations in free text. Their completeness checks are closest to our export audit.

\textbf{Attribution and verbatim citation.} Attribution asks whether a given
source \emph{supports} generated text, a G4 question
\cite{gao2023alce,rashkin2023ais,min2023factscore,zhang2025longcite,slobodkin2024attributefirst}.
Its terminology is inconsistent \cite{schreieder2026survey}. Closest to G1,
Zhang et al.\ match verbatim clinical citations at exact, normalized, and
elided tiers \cite{zhang2026verifiable}. A trait-extraction
pipeline likewise separates a quotation's presence from its support
\cite{wang2026registry}. We add a pipeline audit
and a verifier with a declared $\pi$, source offsets, and
replayable per-extraction evidence. Grammar-constrained decoding
\cite{willard2023outlines,dong2025xgrammar} can require a quotation field,
but a source-independent schema cannot require that its text is copied from the source. Anthropic's API returns
character offsets into a supplied plain-text document \cite{anthropic2025citations},
and Gemini's grounding metadata maps response segments to retrieved chunks
\cite{google2025grounding}. Neither declares when a span counts as a match. Validator libraries check
provenance by embedding similarity or with an LLM judge
\cite{guardrails2024provenance}, and RapidFuzz
\cite{rapidfuzz2026} scores similarity without guards. The TRUE benchmark and the AttrScore and AlignScore scorers
\cite{honovich2022true,yue2023attrscore,zha2023alignscore}
address G4, not G1.

\textbf{High-stakes domains.} A financial study attaches
a quotation to each annual-report (10-K) risk factor but reports no check
against the filing \cite{dolphin2026taxonomy}. Knowledge-graph extraction
can anchor triple elements to source spans \cite{yang2026aevs}. The EU AI Act \cite{euaiact2024} requires traceable
event logs from high-risk systems.

%% file: sections/03_design.tex
\section{\gtrex{}: Design}
\label{sec:gtrex}

How can someone else recompute a verdict? With the built-in tiers, it depends only on the source, quotation, policy, package and Python versions, Unicode tables and, for G2, the supplied offsets. \gtrex{} \cite{gtrex2026} records these in its certificates and run manifest. It verifies G1 and G2, and audits exports for missing evidence (part of G0). G3 and G4 need a reader or a model (Fig.~\ref{fig:levels}).

\subsection{Tiers, policies, and verdicts}
\label{sec:vocab}

\begin{figure}[t]
\centering
\def\dif#1{\textcolor{coralline}{\textbf{#1}}}%
\def\fr#1{\textsf{#1}}%
\begin{tikzpicture}[x=1cm,y=1cm, font=\scriptsize,
  tier/.style={anchor=base west, align=left, text width=2.45cm, inner sep=0pt},
  pair/.style={anchor=base west, align=left, text width=2.3cm, inner sep=0pt},
  note/.style={anchor=base west, align=left, text width=3.05cm, inner sep=0pt, text=black!65,
    execute at begin node={\hyphenpenalty=10000\exhyphenpenalty=10000\relax}},
  cut/.style={line width=0.7pt, dash pattern=on 3pt off 1.6pt},
  cutlab/.style={anchor=east, inner xsep=0pt, inner ysep=0pt, font=\footnotesize}]
\node[anchor=base west, inner sep=0pt, text=black!65] at (0,-0.19) {tier: what it forgives};
\node[anchor=base west, inner sep=0pt, text=black!65] at (3.1,-0.19) {quotation $s$ over source $C$};
\draw[black!45, line width=0.4pt] (0,-0.33) -- (8.67,-0.33);
\def\bandtop{-4.15}\def\bandbot{-4.97}
\fill[goldfill] (-0.08,\bandbot) rectangle (8.75,\bandtop);
\foreach \s in {-0.90,-0.75,...,8.70} {%
  \pgfmathsetmacro\xa{max(\s,-0.08)}\pgfmathsetmacro\xb{min(\s+0.82,8.75)}%
  \draw[goldline!60, line width=0.35pt] (\xa,{\bandbot+\xa-\s}) -- (\xb,{\bandbot+\xb-\s});}
\fill[goldfill] (-0.08,{\bandbot+0.08}) rectangle (8.75,{\bandtop-0.08});
\def\row#1#2#3#4#5{%
  \node[tier] at (0,#1) {\textbf{#2}\\[1pt]\textcolor{black!65}{#3}};
  \node[pair] at (3.1,#1) {\fr{#4}\\[1pt]\fr{#5}};}
\row{-0.65}{1 exact}{declared markers only}{were \$0 and \$199}{were \$0 and \$199}
\row{-1.61}{2 whitespace}{line breaks, extra spaces}{of the\dif{\textvisiblespace}years ended}{of the\dif{\textbackslash n}years ended}
\row{-2.355}{3 typography}{entities, quotes, dashes, non-breaking hyphens}{R\dif{\&}D costs}{R\dif{\&amp;}D costs}
\row{-3.38}{4 case}{letter case}{\dif{m}W}{\dif{M}W}
\node[tier, text width=3.0cm] at (0,-4.47) {\textbf{5 skeleton}\enspace\textcolor{goldtext}{unsound}\\[1pt]\textcolor{black!65}{punctuation and spaces}};
\node[pair] at (3.1,-4.47) {\fr{\$100 million}\\[1pt]\fr{\dif{(}\$10\dif{.}0 million\dif{)}}};
\node[note, text=goldtext] at (5.65,-4.47) {both become \fr{100million}:\\[1pt]a different number matches};
\node[note] at (5.65,-0.65) {part of a 10-K quotation};
\node[note] at (5.65,-1.61) {another part; the whole\\[1pt]quotation first matches here};
\node[note] at (5.65,-3.38) {merges \fr{mW} and \fr{MW}:\\[1pt]case matters in units};
\def\cut#1#2#3#4{%
  \node[cutlab, text=#3] (lab) at (8.67,#1) {#4};
  \draw[cut, #2] (0,#1) -- ([xshift=-2pt]lab.west);}
\def\pol#1{{\small\textsc{#1}}}%
\cut{-1.20}{tealline}{tealtext}{\pol{strict}: tier 1}
\cut{-3.95}{tealline}{tealtext}{\pol{default}: tiers 1--4}
\cut{-5.17}{goldline}{goldtext}{\pol{permissive}: tiers 1--5 (needs {\ttfamily\scriptsize allow\_unsound})}
\end{tikzpicture}
\caption{The normalization ladder. We take the tightest tier that matches the whole quotation at token boundaries. Its offset map locates the source span. A match only below the policy's cut (dashed line) fails G1 (\texttt{grounded\_loose} if the policy tests that tier). Bold marks differences. \textsf{\textvisiblespace} is a space and \textsf{\textbackslash n} a line break. Pairs at tiers 3--5 are constructed.}
\label{fig:ladder}
\end{figure}
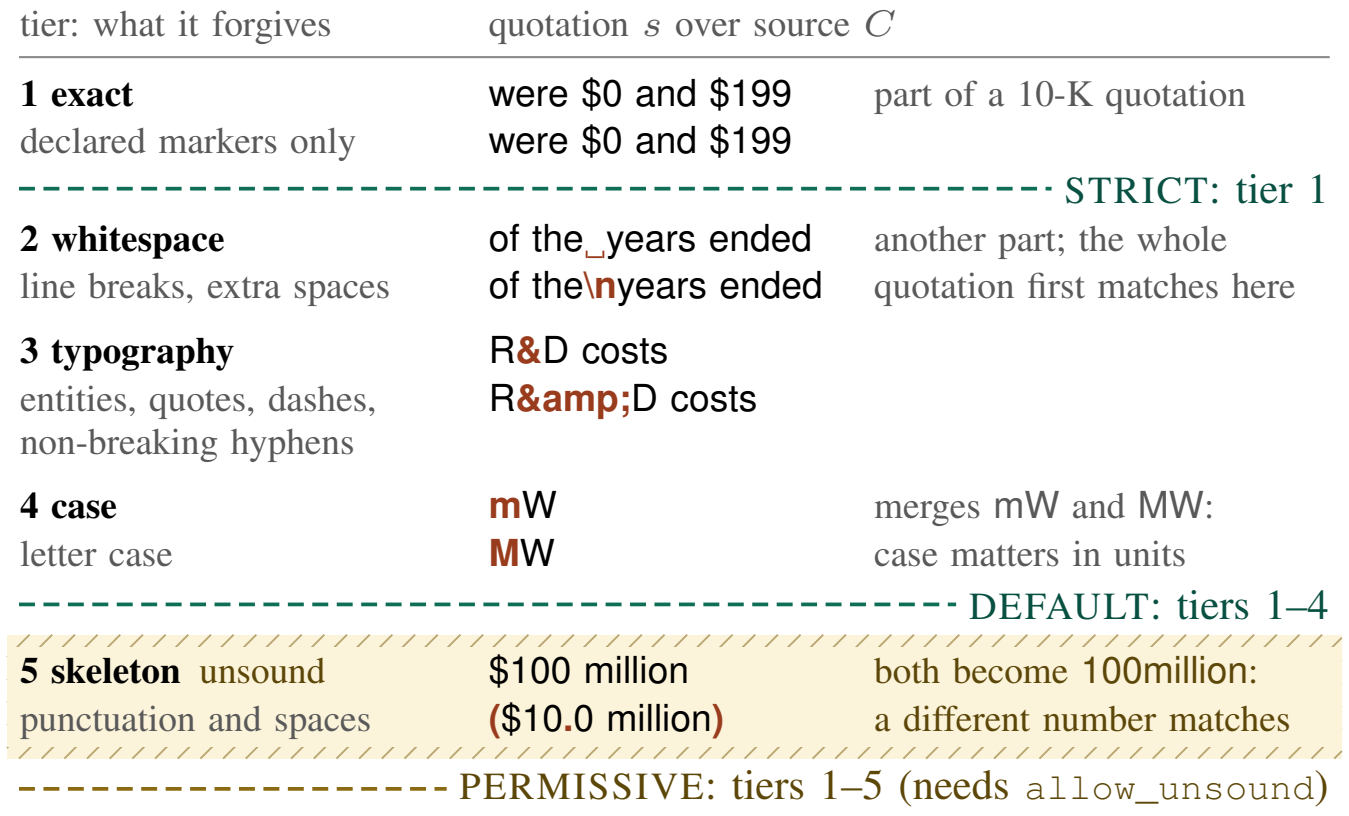

Table~\ref{tab:vocab} defines our terms. The five cumulative tiers form the
\emph{ladder}, and Fig.~\ref{fig:ladder} shows what each one forgives.

\begin{table}[t]
\caption{Our vocabulary: tiers, policies, verdicts, and repair guards.}
\label{tab:vocab}
\centering\footnotesize
\setlength{\tabcolsep}{0pt}\setlength{\aboverulesep}{1.2pt}\setlength{\belowrulesep}{2.2pt}
\newcommand{\vc}[1]{{\ttfamily #1}}%
\newcommand{\vh}[1]{\multicolumn{1}{@{}c@{}}{\textbf{#1}}}%
\newcommand{\von}{$\bullet$}%
\newcommand{\vof}{\textcolor{black!65}{--}}%
\newcommand{\vwide}[1]{\multicolumn{4}{@{}>{\raggedright\arraybackslash}p{0.715\columnwidth}@{}}{#1}}
\newcommand{\vnote}[1]{\multicolumn{5}{@{}p{\columnwidth}@{}}{\raggedright #1}}
\begin{tabular}{@{}>{\raggedright\arraybackslash}p{0.285\columnwidth}%
>{\raggedright\arraybackslash}p{0.55\columnwidth}%
>{\centering\arraybackslash}p{0.055\columnwidth}%
>{\centering\arraybackslash}p{0.055\columnwidth}%
>{\centering\arraybackslash}p{0.055\columnwidth}@{}}
\toprule
\textbf{Tier} (cumulative) & \textbf{What it forgives} & \vh{S} & \vh{D} & \vh{P} \\
\midrule
\vc{exact}      & declared markers only & \von & \von & \von \\
\vc{whitespace} & line breaks, extra spaces & \vof & \von & \von \\
\vc{typography} & entities, quotes, dashes, non-breaking hyphens & \vof & \von & \von \\
\vc{case}       & letter case & \vof & \von & \von \\
\vc{skeleton}\smash{\udag} & punctuation and spaces & \vof & \vof & \von \\
\addlinespace[3pt]
\textbf{Policy} & \multicolumn{4}{@{}l@{}}{\textbf{Accepts the tiers marked \von\ in its column}} \\
\addlinespace[1pt]
\makebox[1.22em][l]{S}\textsc{strict}     & \vwide{our suggestion for engineering applications} \\
\makebox[1.22em][l]{D}\textsc{default}    & \vwide{our default for business and legal applications} \\
\makebox[1.22em][l]{P}\textsc{permissive} & \vwide{as checkers that strip punctuation do} \\
\midrule
\textbf{Verdict} & \multicolumn{4}{@{}l@{}}{\textbf{The quotation is}} \\
\addlinespace[1pt]
\vc{grounded}        & \vwide{contained at an accepted tier} \\
\vc{grounded\_loose} & \vwide{contained only at a tier past the policy's cut (it fails)} \\
\vc{stitched}        & \vwide{an ellipsis quotation (under \textsc{default}): contained at no tier, but every fragment has 8+ tokens and is grounded} \\
\vc{unlocated}       & \vwide{contained at no tier, in the source (G1) or at the stored offsets (G2); not the same as fabricated} \\
\vc{degenerate}      & \vwide{without a letter or digit: nothing to verify} \\
\midrule
\textbf{Guard} (in order) & \multicolumn{4}{@{}l@{}}{\textbf{Optional repair refuses a substitution when}} \\
\addlinespace[1pt]
1\enspace numeric  & \vwide{the span lacks a quoted figure or scale word, changes a recognized sign, or reorders the figures (allowed if line breaks and wide spaces suggest a table row)} \\
2\enspace polarity & \vwide{watched negation or modal words differ, including negations just before the span, or the span lacks or reorders the quotation's watched direction words} \\
3\enspace span     & \vwide{too few of the quotation's tokens are matched, or the span is much longer, not counting declared markers} \\
4\enspace boundary & \vwide{an end of the span cuts a token} \\
\bottomrule
\vnote{\rule{0pt}{2.4ex}\udag\,Unsound (needs \vc{allow\_unsound}): may merge different statements.}\\
\end{tabular}
\end{table}

\textbf{Policy as data.} A \code{Policy} $\pi$ records the cut, boundary rules, declared markers (layout marks a parser inserts), guards, and repair threshold. It declares which tiers it treats as sound (an assumption, not a proof). Even case folding merges \textsf{mW} with \textsf{MW} (Fig.~\ref{fig:ladder}). The policy identifier covers the verifier revision and optional upstream identifiers for the parser and prompt, which were empty in our runs. The verifier revision changes when the same settings would give a different verdict or repair decision.

\subsection{Certificates with offsets}

A JSON certificate records the verdict, tier, declared soundness, certified span, and identifiers for the source and policy. \code{span\_text} preserves the source characters even across removed markers. Offsets are zero-based code-point indices in a half-open interval. The boundary rule protects words, signs next to digits, decimals, grouped numbers, and times. For G2, \code{verify\_at} requires a match at exactly the supplied offsets. If the quotation is \code{unlocated}, it reports whether a match exists at other offsets. Callers must bind each certificate to its extraction. The identifiers provide no authentication.

\subsection{Manifests and PROV}
\label{sec:manifest}

The run manifest records the tool, Python, and Unicode versions, the full policy, and the ladder profile (counts by tightest tier). A companion script in the repository maps certificates and manifest to the W3C PROV data model \cite{w3cprov}, written as PROV-JSON. We represent the source text, stored quotation, and certified span as PROV entities. The span \code{wasQuotedFrom} the source and carries the offsets as its location, and the verdict and tier are its attributes. The verification run is an activity associated with \gtrex{}, a software agent, with the policy as its plan. The manifest is a bundle. An example export round-trips through the reference \code{prov} library.

\subsection{Guarded repair}
\label{sec:repair}

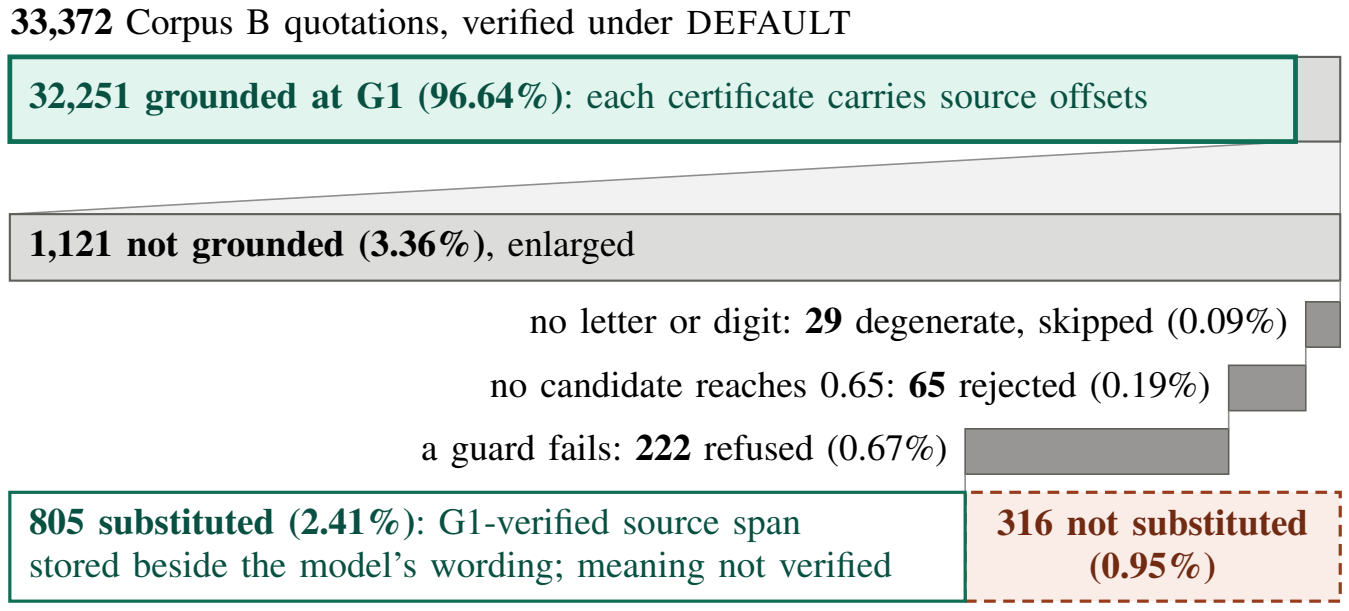
\begin{figure}[t]
\centering
\begin{tikzpicture}[x=1cm,y=1cm]
\tikzset{
  wkeep/.style={fill=tealfill, draw=tealline, line width=0.9pt},
  wsub/.style={fill=white, draw=tealline, line width=0.6pt},
  wmiss/.style={fill=grayline!22, draw=grayline, line width=0.4pt},
  wout/.style={fill=grayline!65, draw=grayline, line width=0.3pt},
  wllm/.style={fill=coralfill, draw=coralline, line width=0.6pt, dash pattern=on 2.2pt off 1.4pt},
  wlab/.style={font=\scriptsize, inner sep=0pt, text=black},
  wcon/.style={grayline!70, line width=0.3pt},
}
\node[wlab, anchor=south west] at (0,0.09) {\textbf{33{,}372} Corpus B quotations, verified under {\fontsize{8.2}{9}\selectfont\textsc{default}}};
\fill[grayline!8] (8.504,-0.56) -- (0,-1.04) -- (8.8,-1.04) -- (8.8,-0.56) -- cycle;
\draw[wcon] (8.504,-0.56) -- (0,-1.04);
\draw[wcon] (8.8,-0.56) -- (8.8,-1.04);
\draw[wmiss] (8.504,-0.56) rectangle (8.8,0);
\draw[wkeep] (0,-0.56) rectangle (8.504,0);
\node[wlab, text=tealtext, anchor=west] at (0.12,-0.28)
  {\textbf{32{,}251 grounded at G1 (96.64\%)}: each certificate carries source offsets};
\draw[wmiss] (0,-1.48) rectangle (8.8,-1.04);
\node[wlab, anchor=west] at (0.12,-1.26) {\textbf{1{,}121 not grounded (3.36\%)}, enlarged};
\draw[wout] (8.572,-1.92) rectangle (8.8,-1.62);
\node[wlab, anchor=east] at (8.46,-1.77) {no letter or digit: \textbf{29} degenerate, skipped (0.09\%)};
\draw[wout] (8.062,-2.34) rectangle (8.572,-2.04);
\node[wlab, anchor=east] at (7.95,-2.19) {no candidate reaches 0.65: \textbf{65} rejected (0.19\%)};
\draw[wout] (6.319,-2.76) rectangle (8.062,-2.46);
\node[wlab, anchor=east] at (6.21,-2.61) {a guard fails: \textbf{222} refused (0.67\%)};
\draw[wcon] (8.8,-1.48) -- (8.8,-1.62);
\draw[wcon] (8.572,-1.92) -- (8.572,-2.04);
\draw[wcon] (8.062,-2.34) -- (8.062,-2.46);
\draw[wcon] (6.319,-2.76) -- (6.319,-2.88);
\draw[wllm] (6.319,-3.60) rectangle (8.8,-2.88);
\node[wlab, text=coraltext, anchor=center, align=center] at (7.56,-3.24)
  {\textbf{316 not substituted}\\\textbf{(0.95\%)}};
\draw[wsub] (0,-3.60) rectangle (6.319,-2.88);
\node[wlab, text=tealtext, anchor=west, align=left] at (0.12,-3.24)
  {\textbf{805 substituted (2.41\%)}: G1-verified source span\\stored beside the model's wording; meaning not verified};
\end{tikzpicture}
\caption{Repair on Corpus B at threshold 0.65 after \textsc{default} verification. Percentages are of all 33{,}372 quotations. The 316 not substituted could go to an LLM check or re-extraction. Section~\ref{sec:repair-results} reports the reader judgments.}
\label{fig:cascade}
\end{figure}

A \code{Repairer} aligns a near miss to a source span by seed-and-extend
local alignment \cite{altschul1990blast,smith1981local}, which grows short
exact matches into a longer span. A near miss is a
quotation that failed verification or was grounded only at an unsound tier.
A candidate must clear the threshold and four guards
(Table~\ref{tab:vocab}, Fig.~\ref{fig:cascade}). The guards catch mismatches that a similarity
score can miss. A repair stores the source's characters beside the model's
wording, with certificates for both. No guard proves faithfulness, so readers judged a sample (Section~\ref{sec:repair-results}).

\subsection{Export audit and calibration}
\label{sec:audit}

\code{gtrex audit-export} checks every populated CSV answer for missing evidence. It counts evidence placeholders such as \q{N/A} and \q{[]} as missing (Corpus E, Table~\ref{tab:data}; Section~\ref{sec:b-pipeline}). \code{calibrate} certifies a threshold from labeled repairs by Learn-then-Test \cite{angelopoulos2025ltt}. By default, it refuses when examples share a document (group) label. Our threshold of 0.65 from the Corpus C pipeline (Table~\ref{tab:data}) is uncalibrated (see Section~\ref{sec:limits}).

%% file: sections/04_data.tex
\begin{table}[t]
\caption{Five corpora of extractions. We checked Corpus A against the re-parsed MD\&A and Corpus B against the windows the models saw. Verification called no model.}
\label{tab:data}
\centering\footnotesize
\setlength{\tabcolsep}{3pt}
\begin{tabular}{@{}l>{\raggedright\arraybackslash}p{0.575\columnwidth}@{\hspace{5pt}}r@{\hspace{2pt}}l@{}}
\toprule
\textbf{Corpus} & \textbf{Text available for the audit} & \multicolumn{2}{@{}c@{}}{\textbf{Records}} \\
\midrule
A MD\&A & Item~7 re-parsed from 3{,}629 10-Ks;\newline accounting relations (2000--25); 3~models & 186{,}539 & quotes \\
B Study & the 708 windows the 10~models saw;\newline 6 legal, financial, patent, and news domains & 33{,}372 & quotes \\
C Risk & chunk, final raw response, stored output; & 37{,}022 & quotes \\
and shock & 4{,}000 successful jobs sampled, 2~models & & (raw) \\
D Covenants & re-parsed source, stored quotes and offsets;\newline first 10{,}000 rows of a sorted export & 10{,}000 & quotes \\
E Tax & 8 final CSV exports of tax positions\newline from 10-K filings (populated answer cells) & 218{,}438 & answers \\
\bottomrule
\end{tabular}
\end{table}

\begin{table}[t]
\caption{Corpus B by model (708 windows each). Rates cover returned quotations only and do not rank the models (Section~\ref{sec:limits}).}
\label{tab:models}
\centering\footnotesize
\setlength{\tabcolsep}{3pt}
\begin{tabular}{@{}lrrrccc@{}}
\toprule
 & \multicolumn{2}{@{}c@{}}{\textbf{Responses kept}} & & \multicolumn{3}{c@{}}{\textbf{Grounded at G1 (\%)}} \\
\cmidrule{2-3}\cmidrule(l{3pt}){5-7}
\textbf{Model} & \textbf{All} & \textbf{Empty} & \textbf{Quotes} & \textsc{strict} & \textsc{default} & \textsc{perm.} \\
\midrule
Claude Sonnet~5 & 702 & 212 & 3{,}787 & 91.31 & 99.39 & 99.52 \\
GPT-6 Luna & 708 & 303 & 3{,}148 & 85.48 & 99.02 & 99.17 \\
GPT-OSS 120B~\cite{openai2025gptoss120bgptoss20bmodel} & 708 & 253 & 1{,}771 & 69.90 & 93.45 & 95.65 \\
Qwen~3.8 27B~\cite{qwen38} & 708 & 252 & 3{,}962 & 82.51 & 98.31 & 98.44 \\
Mistral Small~3.2 24B & 708 & 156 & 4{,}724 & 79.34 & 95.66 & 97.86 \\
Qwen~3.5 9B~\cite{qwen3.5} & 708 & 356 & 3{,}007 & 74.63 & 95.24 & 97.90 \\
Qwen~3.5 4B~\cite{qwen3.5} & 708 & 345 & 2{,}188 & 70.20 & 95.38 & 98.31 \\
MiMo-V2.6 9B~\cite{mimo2026v26} & 708 & 260 & 2{,}957 & 74.64 & 94.39 & 96.55 \\
Gemma~4 E2B~\cite{gemmateam2026gemma4} & 708 & 143 & 3{,}653 & 78.05 & 93.62 & 95.48 \\
Muse Glimmer~\cite{museglimmerteam2026museglimmer30b} & 708 & 228 & 4{,}175 & 84.19 & 99.14 & 99.62 \\
\midrule
Pooled & 7{,}074 & 2{,}508 & 33{,}372 & 80.18 & 96.64 & 98.00 \\
\bottomrule
\end{tabular}
\end{table}

\begin{table*}[t]
\caption{Seven real cases: the model's quotation above the parsed source,
differing or key words aligned and in bold. Then a common check, {\upshape\gtrex{}}
under \textsc{default} (repair at 0.65), and our reading (italic). [\ldots] marks our cuts, \textbf{\ldots}
the model's ellipsis, {\upshape\textbackslash n} a line break.}
\label{tab:cases}
\centering\footnotesize
\newcommand{\df}[1]{\textbf{#1}}%
\newcommand{\cd}[1]{\texttt{#1}}%
\newcommand{\lab}[1]{\makebox[56pt][l]{\rmfamily\bfseries #1}}%
\newcommand{\src}[1]{\makebox[56pt][l]{\rmfamily\itshape #1}}%
\newcommand{\out}[3]{\makebox[56pt][l]{}\makebox[124pt][l]{#1}\gtrex{}: #2\hfill\textit{#3}}%
\newcommand{\pair}[3]{{\sffamily\begin{tabular}{@{}ll#1@{}}#2\\#3\end{tabular}}}%
\newcommand{\sep}{\specialrule{0.3pt}{1.0pt}{1.5pt}}%
\setlength{\tabcolsep}{0pt}
\renewcommand{\arraystretch}{0.96}
\begin{tabular}{@{}p{\textwidth}@{}}
\toprule
\pair{ll}{\lab{Gemma~4 E2B} & [\ldots] recalculated based~ & on the new figure of~ & \df{\$425,000.}}
          {\src{B court} & [\ldots] recalculated based\df{\textbackslash n\textbackslash n}\kern1.2pt & on the new figure of~ & \df{\$425,000.14}}\\
\out{whitespace-collapsed search: found}{\cd{unlocated} (boundary rule); numeric guard refuses repair}{the 14 is a footnote marker}\\
\sep
\pair{rlll}{\lab{Mistral} & The ceramic inkjet ink~ & \df{of} & ~claim~ & \df{18} & ~wherein [\ldots]}
           {\src{B patent} & The ceramic inkjet ink~ & \df{according to} & ~claim~ & \df{13} & ~wherein [\ldots]}\\
\out{fuzzy match: difflib ratio 0.94}{\cd{unlocated}; numeric guard refuses repair}{misquote: the claim's dependency changed}\\
\sep
\pair{ll}{\lab{Qwen~3.5 9B} & The control unit 110~ & \df{determines} & ~the light transmittance [\ldots]}
         {\src{B patent} & The control unit 110~ & \df{may determine} & ~the light transmittance [\ldots]}\\
\out{fuzzy match: difflib ratio 0.98}{\cd{unlocated}; polarity guard refuses repair}{misquote: a possibility made definite}\\
\sep
\pair{ll}{\lab{MiMo} & & It currently has a Zacks Rank \#2. & }
         {\src{B news} & \df{Carlsberg} [\ldots]~ & It currently has a Zacks Rank \#2. & ~[\ldots] \df{General Mills} [\ldots] It currently has a Zacks Rank \#2.}\\
\out{exact substring search: found}{\cd{grounded} at the first match; G2 needs stored offsets}{means the General Mills occurrence}\\
\sep
\pair{llllll}{\lab{GPT-OSS} & [\ldots] restrictive covenants including~ & \df{\ldots}~ & a~ & \df{minimum interest coverage} & ~ratio of~ & \df{3.0} & ~to 1.0}
            {\src{B covenant} & [\ldots] restrictive covenants including~ & & a~ & \df{maximum consolidated leverage} & ~ratio of~ & \df{3.5} & ~to 1.0}\\
\out{nearest span: difflib ratio 0.91}{\cd{stitched}; numeric guard refuses repair}{that span states another covenant ratio}\\
\sep
\pair{ll}{\lab{Nemotron} & [\ldots] issuance of approximately~ & \df{663,535} & ~shares [\ldots]}
         {\src{A MD\&A} & [\ldots] issuance of approximately~ & \df{664,612} & ~shares [\ldots]}\\
\out{figure search: found elsewhere}{\cd{unlocated}; numeric guard refuses repair}{blends two inconsistent filing sentences}\\
\sep
\pair{ll}{\lab{Qwen~3.6} & [\ldots] Cost of goods sold decreased by 22\%~ & \df{\ldots} & ~a \$11 million benefit [\ldots]}
         {\src{A MD\&A} & [\ldots] Cost of goods sold decreased by 22\%~ & \df{due to lower Net sales, lack of recurring losses} [\ldots] \df{and} & ~a \$11 million benefit [\ldots]}\\
\out{fragment search: both found}{\cd{stitched}; polarity guard refuses repair}{the omitted causes change the attribution}\\
\bottomrule
\end{tabular}
\end{table*}

\section{Data}
\label{sec:data}

Table~\ref{tab:data} lists the corpora. All five come from real research runs. The 10-K is an annual report that companies file with the U.S.\ Securities and Exchange Commission (SEC). Item~7 is the Management's Discussion and Analysis (MD\&A).

\textbf{Corpus A} holds accounting relations from the MD\&A of
3{,}629 10-K filings. We re-parsed the MD\&A for verification (Section~\ref{sec:limits}). Each relation has an evidence quotation and may carry an amount
and a period. Three models produced them: Gemma~4 31B~\cite{gemmateam2026gemma4}, Nemotron~3 Super
120B-A12B~\cite{nvidia_nemotron_3_2025} and Qwen~3.6 35B-A3B~\cite{qwen36_35b_a3b}. Gemma covers 283 filings with quotations
(2024--25), Nemotron 3{,}624 and Qwen 3{,}609 (both 2000--25).

\textbf{Corpus B} comes from our September 2026 study of ten models: two
hosted and eight open-weight models run locally (Table~\ref{tab:models}).
The models extracted quoted
evidence from 708 windows of at most 12{,}000 characters. The windows cover 30 documents in each of six domains: 10-K MD\&A, debt covenants, court opinions, patent applications, platform terms of service, and news. The MD\&A documents come from Corpus A's filings and the covenant windows from the covenant pipeline~\cite{gun2026bl}. Reasoning was off or at its lowest
setting. We kept one response per model and window and repeated a call
only after a failed or invalid response (48 repeated calls, 7{,}128 in all). The eight local
models ran at temperature 0 (0.3 on a retry), the hosted models through
tools that expose no temperature, and we set no seed. No quotation check ran during
extraction. Instead, we verified the raw quotations afterwards against the
windows the models saw. Of 7{,}080 planned
model--window pairs, we accepted a response for 7{,}074 (all missing pairs are Claude Sonnet~5's), and 2{,}508 of those
are empty. Empty responses are concentrated in covenants (74\%
of their responses) and terms of service (43\%). Therefore, grounding
rates cover returned quotations only. The median quotation has 25 words,
and 1.1\% have fewer than five.

\textbf{Corpus C} contains stored outputs from the risk and shock pipeline~\cite{gun2026acl}, which reads Items~1, 1A, and~7 of 10-K filings (Business, Risk Factors, and MD\&A).
From each of two runs (Qwen~3.6 35B-A3B, Gemma~4 31B), we sampled
2{,}000 random successful jobs, which have both a final raw response and a
stored output, and kept each job's chunk. The 4{,}000 raw responses hold
37{,}022 quotations.
\textbf{Corpus D} contains quotations and character offsets from the first 10{,}000 rows of a sorted export from the covenant pipeline~\cite{gun2026bl}. \textbf{Corpus E} holds all eight
final CSV exports of a pipeline that extracts tax positions from 10-K
filings. A tax position is a stance a company takes on its tax returns,
as discussed in its 10-K.

%% file: sections/05_results.tex
\section{Experiments and Results}
\label{sec:results}

\subsection{A catalogue of failures}
\label{sec:breaks}

\begin{table}[t]
\caption{Corpus B by domain. In the parsed MD\&A, \textsc{default}
grounds 4{,}115 more quotations than \textsc{strict}. Of these, 4{,}065
differ only in whitespace.}
\label{tab:domains}
\centering\footnotesize
\begin{tabular}{@{}lrccc@{}}
\toprule
& & \multicolumn{3}{c@{}}{\textbf{Grounded at G1 (\%)}} \\
\cmidrule(l{\tabcolsep}){3-5}
\textbf{Domain} & \textbf{Quotes} & \textsc{strict} & \textsc{default} & \textsc{permissive} \\
\midrule
MD\&A       & 9{,}144  & 50.61 & 95.61 & 97.07 \\
Covenants   & 1{,}402  & 90.87 & 97.36 & 97.79 \\
Court opinions & 2{,}538 & 63.28 & 93.81 & 97.12 \\
Patents     & 14{,}801 & 96.78 & 98.18 & 98.65 \\
Terms of service & 2{,}254 & 92.15 & 96.10 & 97.60 \\
News        & 3{,}233  & 88.09 & 94.77 & 98.73 \\
\midrule
Pooled      & 33{,}372 & 80.18 & 96.64 & 98.00 \\
\bottomrule
\end{tabular}
\end{table}

\begin{table}[t]
\caption{Share of quotations grounded at G1 (\%), cumulative down the
ladder. Corpus A by model, against the re-parsed MD\&A. Corpus B pooled,
with declared markers.}
\label{tab:policy}
\centering\footnotesize
\setlength{\tabcolsep}{2.1pt}
\newcommand{\tr}[1]{\texttt{#1}}
\newcommand{\pol}[1]{\textsc{#1}}
\begin{tabular}{@{}l@{\hspace{5.5pt}}l@{\hspace{8.1pt}}rrr@{\hspace{10.4pt}}rr@{}}
\toprule
& & \multicolumn{4}{c}{\textbf{Corpus A}} & \multicolumn{1}{@{}r@{}}{\textbf{Corpus B}} \\
\cmidrule(r){3-6}\cmidrule(l{2pt}){7-7}
\textbf{Tier} & \textbf{Policy} & \textbf{all} & \textbf{Gemma} & \multicolumn{1}{r@{\hspace{4.2pt}}}{\textbf{Nemotron}} & \textbf{Qwen} & \textbf{all} \\
\midrule
\multicolumn{2}{@{}l@{}}{Quotations (100\%)} & \llap{186{,}539} & 6{,}791 & 93{,}205 & 86{,}543 & 33{,}372 \\
\midrule
\multicolumn{7}{@{}l}{\emph{Grounded at G1, cumulative down the ladder (\%)}} \\
\tr{exact} & \pol{strict} & \textbf{37.19} & 76.72 & 39.85 & 31.21 & 80.18 \\
\multicolumn{2}{@{}l@{}}{\tr{+whitespace}} & 75.23 & 92.64 & 82.67 & 65.86 & 94.67 \\
\multicolumn{2}{@{}l@{}}{\tr{+typography}} & 75.55 & 93.46 & 83.16 & 65.95 & 96.01 \\
\tr{+case} & \pol{default} & \textbf{76.41} & 93.74 & 84.08 & 66.79 & 96.64 \\
\tr{+skeleton}\smash{\udag} & \pol{permissive} & \textbf{80.58} & 95.60 & 88.75 & 70.59 & 98.00 \\
\multicolumn{7}{@{}l}{\emph{Not grounded at any tier (\%)}} \\
\tr{stitched} & & 4.80 & 0.53 & 0.13 & 10.15 & 0.19 \\
\tr{unlocated} & & 14.63 & 3.86 & 11.11 & 19.25 & 1.72 \\
\midrule
\multicolumn{2}{@{}l@{}}{\pol{default}, mojibake reversed} & 82.92 & 93.74 & 89.88 & 74.57 & --- \\
\bottomrule
\end{tabular}

\smallskip
\begin{minipage}{\columnwidth}\footnotesize
\udag{}Unsound. B under \textsc{default}: 3.36\% not grounded
(Fig.~\ref{fig:cascade}) $=$ 1.36 only at \tr{skeleton} (454) $+$ 2.00 at
no tier (0.19 $+$ 1.72 $+$ 0.09 for 29 degenerate; A has 1, from Gemma).
Last row: decoding error reversed (Section~\ref{sec:b-transport}).
\end{minipage}
\end{table}

We group failures by pipeline stage (Fig.~\ref{fig:pipeline}) and grounding level, and say who should fix each one. Table~\ref{tab:cases} shows real cases from both Corpora A and B.

\subsubsection{The source string is a parser's output (G1)}
\label{sec:b-source}

The parsed MD\&A keeps the filings' line breaks. Models join those lines. Of the 4{,}115 Corpus B MD\&A quotations gained from \textsc{strict} to \textsc{default}, 4{,}065 differ only in whitespace (Table~\ref{tab:domains}). The \code{[[HEADING\_CANDIDATE]]} marker remained in 46 of 79 court windows. Declaring it makes 26 quotations pass. Covenant tables keep cell separators (\code{|}), which we also declare as markers. The ingestion team should publish the parser version, an identifier computed from each parsed text, and the marker list.

\subsubsection{Transport changes the evidence (G1)}
\label{sec:b-transport}

In Corpus A, a screen flags 15{,}832 quotations (8.5\%) from two models for mojibake (garbled characters). UTF-8 bytes were decoded as Latin-1 (ISO-8859-1), probably because a server-sent event stream declared no charset and the client's HTTP library fell back to that default. The screen flags 9{,}689 from Qwen and 6{,}143 from Nemotron. Gemma, which was served differently, has none. Reversing the error raises the passing count by 12{,}136 and the \textsc{default} rate from 76.4\% to 82.9\% (Table~\ref{tab:policy}). Therefore, the uncorrected rate mixes model and transport behavior. The inference client should fix this by decoding as UTF-8 and round-tripping known non-ASCII text.

\subsubsection{The quotation is not one span (G1)}
\label{sec:b-quote}

In 8{,}787 Corpus A extractions (10.15\% of Qwen's), Qwen joined fragments
with ellipses. Each fragment occurs in the filing, but the whole quotation
does not. The verifier checks neither their order nor the text between them. It reports these as \code{stitched} (Table~\ref{tab:policy}).
One elided MD\&A quotation drops two of three stated causes of a cost decrease
(Table~\ref{tab:cases}). Another 1{,}187 quotations join source
fragments without an ellipsis (unmarked joins), so they are not
reported as \code{stitched}. Who should fix it: the pipeline owner, in the prompt
(is elision allowed?).

\subsubsection{Equality is a policy (G1)}
\label{sec:b-equal}

Every checker decides which differences in presentation count as equal. In 23 Corpus B quotations, the only differences besides whitespace are non-breaking hyphens (U+2011) that GPT-OSS wrote for ordinary ones. The typography tier accepts them. The skeleton tier maps both \q{Operating loss was (\$10.0 million)} and \q{Operating loss was \$100 million} to \code{operatinglosswas100million}, losing the decimal point and the parentheses that signal a negative amount. The example is constructed: we found no such collision among the 454 Corpus B quotations that match only at the skeleton tier. Who should fix it: whoever reports rates, by publishing the policy and protecting case-sensitive units and numeric punctuation.

\subsubsection{A match can be at the wrong place (G2)}
\label{sec:b-where}

Containment ignores location. A court quotation ending in \q{\$425,000.}
matches the start of \q{\$425,000.14}. The boundary rule sees one figure
and refuses the match at G1, but the 14 is a footnote marker.
Repetition is another problem. A General Mills
extraction first matches an identical Zacks Rank (a stock rating) sentence
about Carlsberg (Table~\ref{tab:cases}). In 738 of 10{,}000 Corpus D
rows, the first matching occurrence is not the stored location. Who
should fix it: the pipeline stores offsets, and the verifier checks that
occurrence.

\subsubsection{Small edits carry large meaning (G1)}
\label{sec:b-edits}

A near miss invites substitution. Yet a small edit can change the
meaning and still keep the similarity score high. A patent quotation begins
\q{The ceramic inkjet ink of claim 18}, where the source reads
\q{according to claim 13} (difflib ratio 0.94). Before \q{higher} and \q{lower} joined the \gtrex{} watched-word list, a
pre-release build at the Corpus C pipeline's threshold of 0.65
substituted source text for all 104 planted
\q{higher}$\leftrightarrow$\q{lower} flips, tested separately from the 1{,}403 edits of Section~\ref{sec:langextract}. The
verbatim substitute passes later quotation checks, but it reverses or drops the
flipped word. Who should fix it: the pipeline owner, by keeping the model's wording,
applying declared guards, and reviewing fields and assertions after repair.

\subsubsection{The pipeline edits the evidence (G0)}
\label{sec:b-pipeline}

A verifier checks the stored evidence, which the pipeline may
already have changed. The Corpus C pipeline normalized every quotation and
clipped it to 60 words. It salvaged fragments or substituted source text
scoring at least 0.65 with no guards, and it stored no offsets.
Stored text differs from model output for 59.5\% of Qwen's quotations
and 22.0\% of Gemma's. Of their stored quotations, 47.2\% and 44.1\%,
respectively, are not character-exact substrings of the source. These edits hide model
behavior. Of Qwen's raw quotations, 45.2\% are grounded under
\textsc{default} and 25.7\% are \code{stitched}. Gemma once quoted \q{will be
left with excess inventory} where the filing says \q{may}, and the
pipeline stored the filing's sentence. For retried jobs (9.2\% of successful Qwen
jobs), only the final attempt survives. Rejecting a response's three outputs when one failed excluded over a fifth of available Item~1A sections from the sample common to all four model runs, disproportionately older and longer ones~\cite{gun2026acl}. In Corpus E, the prompt asked for
an exact evidence sentence or table row per question. Yet the eight exports, with 218{,}438
populated answer cells, have no evidence column. We
cannot tell whether evidence was never generated or was dropped later.
Who should fix it: the pipeline owner, by keeping every raw attempt next to the
rewritten text, and the data consumer, by auditing exports before use.

\subsubsection{Beyond the quotation (G3, G4)}
\label{sec:b-beyond}

A verbatim quotation does not verify the extraction's other fields. Of
the 126{,}002 Corpus A extractions with numeric fields, 10.1\% include a
figure found in neither the quotation nor the re-parsed MD\&A. Among the 15{,}321 such values (one extraction can hold several), 72\%
approximately match a sum, difference, or percentage computed from quoted figures. Such a
value can follow from the quotation (G4) without being stated in it (G3). In 508
extractions from pre-2025 filings, the comparison period reads \q{2025\_vs\_2024}, which matches the prompt's
example. These counts come from a string-level screen, not a labeled evaluation of G3 or G4. Who should fix it: the pipeline owner, by checking fields separately and
labeling derived values.

\subsection{Same extractions, different verdicts}
\label{sec:measure}

How much of a grounding rate is the verifier's choice? A large part. We vary only the policy on fixed outputs. Verification is deterministic, so the policy differences are exact for these outputs, not sampling noise. Degenerate quotations (1 in Corpus A, 29 in B) count in the denominators.

\begin{figure}[t]
\centering
\begin{tikzpicture}[x=0.04cm, y=1pt, font=\scriptsize]
\def\h{9}
\def\ca{8.0pt}\def\cb{39.8pt}\def\cc{80.2pt}
\def\scf{\fontsize{8.2}{9}\selectfont}
\def\bl{6.8}
\newcommand{\pbar}[9]{%
  \fill[tealline] (0,#1) rectangle (#3,#1-\h);
  \fill[tealline!38] (#3,#1) rectangle (#4,#1-\h);
  \fill[goldfill] (#4,#1) rectangle (#5,#1-\h);
  \begin{scope}
    \clip (#4,#1) rectangle (#5,#1-\h);
    \foreach \k in {0,...,82}{\draw[goldline, line width=0.45pt] ([xshift=\k*1.6pt]0,#1) -- ++(-9.6pt,-9.6pt);}
  \end{scope}
  \draw[black!50, line width=0.35pt] (0,#1) rectangle (100,#1-\h);
  \node[anchor=base west, inner sep=0pt, font=\scriptsize#9] at ([xshift=-36.5pt]0,#1-\bl) {#2};
  \node[anchor=base, inner sep=0pt, font=\scriptsize#9] at ([xshift=\ca]100,#1-\bl) {#6};
  \node[anchor=base, inner sep=0pt, font=\scriptsize#9] at ([xshift=\cb]100,#1-\bl) {#7};
  \node[anchor=base, inner sep=0pt, font=\scriptsize#9] at ([xshift=\cc]100,#1-\bl) {#8};
}
\node[inner sep=0pt, anchor=base, font=\scf] at ([xshift=\ca]100,4) {\textsc{strict}};
\node[inner sep=0pt, anchor=base, font=\scf] at ([xshift=\cb]100,4) {\textsc{default}};
\node[inner sep=0pt, anchor=base, font=\scf] at ([xshift=\cc]100,4) {\textsc{permissive}};
\pbar{0}{Corpus A}{37.19}{76.41}{80.58}{37}{76}{81}{\bfseries}
\pbar{-12.8}{\hspace{1.5mm}Gemma}{76.72}{93.74}{95.60}{77}{94}{96}{}
\pbar{-25.6}{\hspace{1.5mm}Nemotron}{39.85}{84.08}{88.75}{40}{84}{89}{}
\pbar{-38.4}{\hspace{1.5mm}Qwen}{31.21}{66.79}{70.59}{31}{67}{71}{}
\pbar{-54.0}{Corpus B}{80.18}{96.64}{98.00}{80}{97}{98}{\bfseries}
\node[text=white, anchor=base, inner sep=0pt, font=\scf] at (18.6,-\bl) {\textsc{strict}};
\node[text=black, anchor=base, inner sep=0pt, font=\scf] at (56.8,-\bl) {+\,\textsc{default}};
\node[text=black!65, anchor=base, inner sep=0pt] at (90.29,-\bl) {no tier};
\draw[goldline, line width=0.4pt] (78.5,0.2) |- (68.5,6.6);
\node[text=goldtext, inner sep=0pt, anchor=base east, font=\scf] at (67.5,4) {+\,\textsc{permissive}};
\end{tikzpicture}
\caption{The policy alone takes the same Corpus A quotations from 37\% to
81\% grounded at G1. Each bar is one group's quotations (100\%). Hatched:
the unsound skeleton tier. Open: not grounded at any tier. Right: the
share each policy accepts (\%). Table~\ref{tab:policy} gives two decimals.
Corpus A is checked against the re-parsed MD\&A, Corpus B against the
windows the models saw.}
\label{fig:policybars}
\end{figure}
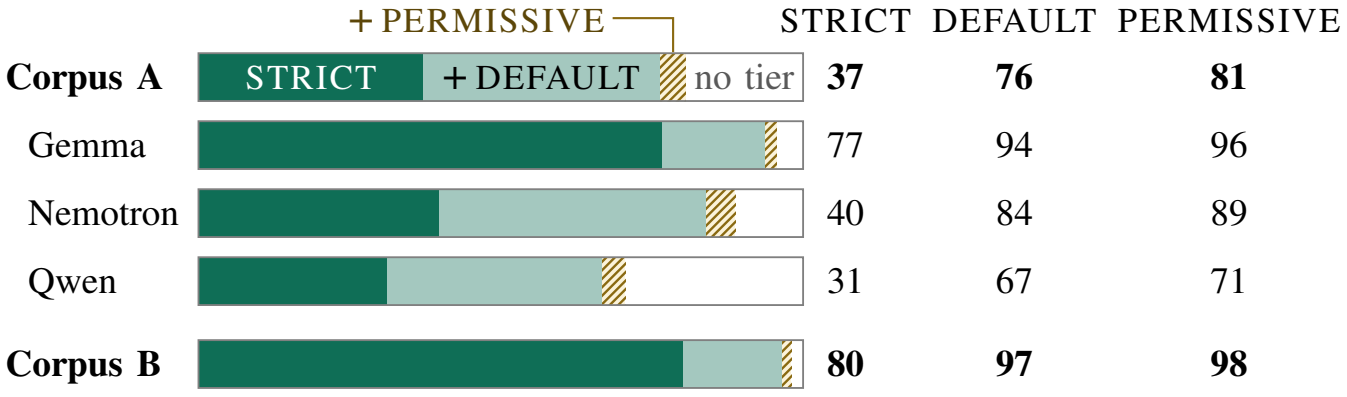

\textbf{Policy.} Across the three policies (Table~\ref{tab:policy} and Fig.~\ref{fig:policybars}), 37.19\%, 76.41\% and 80.58\% of the same Corpus A quotations match the re-parsed MD\&A. This is a spread of 43.39 percentage points: 39.22 from \textsc{strict} to \textsc{default} and 4.17 more to \textsc{permissive}. Reversing mojibake (Section~\ref{sec:b-transport}) adds 6.51 points under \textsc{default}.

\textbf{Model.} In Corpus A, from \textsc{strict} to \textsc{default}, Gemma rises
from 76.7\% to 93.7\% and Qwen from 31.2\% to 66.8\%. The three models cover different filings and years (Section~\ref{sec:data}), so the rates also reflect coverage. Mojibake and stitching explain part of Qwen's lower rates
(Sections~\ref{sec:b-transport} and~\ref{sec:b-quote}). In Corpus B
(Table~\ref{tab:models}), the ten models span 93.5--99.4\% under
\textsc{default} and 69.9--91.3\% under \textsc{strict}, so the
\textsc{strict} spread is more than three times as wide.
Patents supply 44.4\% of Corpus B's quotations from one sixth of its
documents, so pooled rates reflect extraction yield and source mix.

\subsection{A normalized-substring baseline}
\label{sec:baseline}

Does a verifier need more than normalized substring search? For the yes/no verdict, rarely. For offsets, repeats, and stitched quotations, yes (Table~\ref{tab:baseline}). We wrote the baseline to approximate the ladder up to the case tier with a plain substring search in place of the rest of \gtrex{}. It deletes declared markers, decodes HTML entities, folds listed typographic characters and case, collapses whitespace, and calls \code{str.find} with no boundary check. It reaches 99.84\% quotation-level agreement with \textsc{default} in Corpus A and 99.90\% in Corpus B. It shares \gtrex{}'s markers and most of its normalizations, so this agreement is not a comparison with a naive search. With fewer normalizations, \gtrex{} itself accepts fewer quotations (the \code{exact} and \code{whitespace} rows of Table~\ref{tab:policy}).

\begin{table}[t]
\caption{Our normalized-substring baseline against \textsc{default}.
The verdicts nearly always agree. With no map back to source positions,
its \texttt{\upshape str.find} index equals the source start that
{\upshape\gtrex{}} returns for only 47.8\% of shared Corpus B matches.}
\label{tab:baseline}
\centering\footnotesize
\setlength{\tabcolsep}{3pt}
\begin{tabular}{@{}lr@{\hspace{2pt}}lr@{\hspace{2pt}}l@{}}
\toprule
 & \multicolumn{2}{c}{\textbf{A}: all 186{,}539} & \multicolumn{2}{c@{}}{\textbf{B}: all 33{,}372} \\
\midrule
\multicolumn{5}{@{}l}{\emph{Yes/no verdict}} \\
\textbf{same verdict} & \textbf{99.84\%} & & \textbf{99.90\%} & \\
\quad accepted by both & 142{,}370 & & 32{,}240 & \\
\quad accepted by neither & 43{,}865 & & 1{,}098 & \\
accepted by the baseline only & 140 & & 23 & \\
accepted by \gtrex{} \textsc{default} only & 164 & & 11 & \\
\midrule
\multicolumn{5}{@{}l}{\emph{Among quotations both accept: the baseline's index}} \\
equals \gtrex{}'s source start & 141{,}581 & (99.4\%) & 15{,}406 & (\textbf{47.8\%}) \\
differs & 789 & & 16{,}834 & \\
\midrule
\multicolumn{5}{@{}l}{\emph{Misses and repeats after normalization}} \\
stitched or skeleton-only, ``not found'' & 16{,}721 & & 519 & \\
shared match recurs in window & \llap{not counted} & & 424 & \\
\bottomrule
\end{tabular}
\end{table}

The disagreements are policy differences. Of the 34 in Corpus B, the baseline alone
accepts 23 that \gtrex{}'s boundary rule refuses (10 at the
\q{\$425,000.} footnote of Section~\ref{sec:b-where}, 12 faithful list items, and
a page marker). \textsc{default} alone accepts 11 with a zero-width
space or a minus sign. So the extra checks change few verdicts, and we
do not count these as errors prevented.
The benefit is in what a verdict carries. Among quotations both accept, the
baseline's index into the normalized string equals the source start that
\gtrex{} returns for 99.4\% in A (its parser emits single-spaced text) but
for only 47.8\% in B. A substring search could add a map from normalized to source positions. Ours has none, so the 47.8\% shows a step that \gtrex{} supplies, not a limit of substring search. The G1 \code{verify}
call returns the first occurrence at the tightest matching tier. However, 424 of the shared
Corpus B matches recur in their normalized window, and only
\code{verify\_at} checks a stored occurrence. In Corpus D, the first match is not the stored one
in 738 of 10{,}000 rows (Section~\ref{sec:b-where}). The baseline reports stitched and
skeleton-only quotations (16{,}721 of 16{,}722 in A, all 519 in B) as
not found, where \gtrex{} names the verdict. Verification costs
0.16~ms per Corpus B quotation (Section~\ref{sec:speed}).

\subsection{Auditing LangExtract}
\label{sec:langextract}

Can LangExtract's highlight serve as a G1 verdict? Not under its default
settings, with which version 1.7.0 locates all 1{,}403 planted
meaning-changing edits. With lesser and fuzzy matching off, it locates none of the
1{,}403 but also misses 476 of the 32{,}251 quotations that \gtrex{} grounds
(Table~\ref{tab:le-real}).

LangExtract \cite{langextract2025}, Google's open-source extraction
library, attaches a source location to each extraction for highlighting
and calls this grounding. In version 1.7.0, \code{Resolver.align}
compares lowercased tokens and returns a \code{char\_interval} with a
status. The status is \code{MATCH\_EXACT} when the whole token sequence
occurs, and \code{MATCH\_LESSER} when a \code{difflib} matching block
\cite{ratcliff1988gestalt} starts at the first token (with no minimum
length). It is \code{MATCH\_FUZZY} when a common-subsequence span
covers at least 75\% of the tokens and meets a density rule. A partial highlight can locate an entity, but it does not verify a whole quotation.

We aligned each Corpus B quotation against its window, one per call, under three
settings: the defaults, lesser matching off, and both lesser and fuzzy
matching off (Table~\ref{tab:le-real}). With the defaults, 33{,}339 of
33{,}343 non-degenerate quotations get an interval. These include 1{,}088 (3.3\%) that
\gtrex{} does not ground, among them the \q{claim 18} and
\q{determines} misquotations of Table~\ref{tab:cases}.

\begin{table}[t]
\caption{Each LangExtract 1.7.0 setting we ran locates the planted edits, misses
quotations that {\upshape\gtrex{}} grounds, or both.}
\label{tab:le-real}
\centering\footnotesize
\setlength{\tabcolsep}{3pt}
\begin{tabular*}{\columnwidth}{@{\extracolsep{\fill}}lrrr@{\hspace{9pt}}r@{}}
\toprule
\emph{LangExtract status} & \multicolumn{3}{c@{\hspace{9pt}}}{\textbf{Corpus B by \gtrex{} \textsc{default}}} & \textbf{Planted} \\
\cmidrule(r{6pt}){2-4}
\emph{with the defaults} & \textbf{all} & \textbf{grounded} & \textbf{not grounded} & \textbf{edits} \\
\midrule
exact match           & 31{,}838 & 31{,}775 & 63      & 0 \\
lesser match          & 1{,}320  & 390      & 930     & 1{,}390 \\
fuzzy match           & 181      & 86       & 95      & 13 \\
no match              & 4        & 0        & 4       & 0 \\
degenerate (not aligned) & 29      & ---      & 29      & 0 \\
\cmidrule(r{6pt}){2-4}\cmidrule(l){5-5}
total                 & 33{,}372 & 32{,}251 & 1{,}121 & 1{,}403 \\
\midrule
\multicolumn{5}{@{}l}{\emph{Located (\textup{\texttt{char\_interval}} assigned) among 33{,}343 in B and 1{,}403 edits}} \\
defaults              & 33{,}339 & 32{,}251 & 1{,}088 & \textbf{1{,}403} \\
lesser off            & 33{,}304 & 32{,}249 & 1{,}055 & \textbf{1{,}403} \\
lesser and fuzzy off  & 31{,}838 & \textbf{31{,}775} & 63 & 0 \\
\bottomrule
\end{tabular*}\par\vspace{2pt}
\parbox{\columnwidth}{\scriptsize\raggedright
\emph{all} $=$ grounded $+$ not grounded. 476 not located $=$ 32{,}251~$-$~31{,}775.}
\end{table}

For the planted edits, we took 150 exactly matching quotations of at least eight words per domain and applied every eligible edit type. This favors long, clean quotations. The 1{,}403 edits planted to change meaning are 414 digit changes, 554 added or removed negations (the word \q{not}), 149 modal-verb swaps, 167 direction swaps, and 119 scale-word swaps. Without lesser matching, all get \code{MATCH\_FUZZY}, since one changed token leaves more than 75\% of the tokens intact. With both off, none is located (Table~\ref{tab:le-real}). \gtrex{} and our normalized-substring baseline reject them all. However, of the 1{,}403, 1{,}402 score at least 0.90 against their source quotation under \code{difflib} (with \code{autojunk} off). Against the window, 1{,}402 score at least 90 under RapidFuzz's partial ratio \cite{rapidfuzz2026}, and 1{,}401 clear both. Thus, a fuzzy threshold at this value accepts nearly all, while the default highlighter locates all.

\subsection{Repair outcomes}
\label{sec:repair-results}

What does guarded repair (Section~\ref{sec:repair}) do with quotations
that fail verification? Of the 1{,}121 Corpus B quotations not grounded
under \textsc{default}, repair at the Corpus C pipeline's threshold of 0.65
substitutes source text for 805. It skips the 29 degenerate ones, rejects 65
for which no candidate reaches the threshold (40 score below it, and 25 have
no candidate), and refuses 222 at a guard (Fig.~\ref{fig:cascade}).
Table~\ref{tab:refusals} groups the 222.
Among the refusals are real counterparts of the planted digit and modal
edits: 28 quotations whose parent claim number differs, and one \q{may determine} turned into \q{determines} (Table~\ref{tab:refusals}). The other local edit is a letter missing from the source.
In 424 of the 805 substitutions, the stored span has the
same case-folded letters and digits as the quotation, so only case,
punctuation, symbols, or spacing differs. Punctuation can still change a figure
(Section~\ref{sec:b-equal}). Another 201 spans only add tokens (runs of letters and digits), 110 only drop them, and 70 add and drop tokens or reorder them.

\begin{table}[t]
\caption{Why repair refused 222 near misses on Corpus B at threshold 0.65,
grouped by the first guard that fails (119 numeric). The patterns are ours.}
\label{tab:refusals}
\centering\footnotesize
\setlength{\tabcolsep}{3pt}
\newcommand{\pat}{\hangindent=1em\hangafter=1\hspace{1em}}
\begin{tabular}{@{}>{\raggedright\arraybackslash}p{0.86\columnwidth}r@{}}
\toprule
\textbf{Guard} (in order) and observed pattern & \textbf{n} \\
\midrule
\textbf{Numeric} & \textbf{119} \\
\pat dependent-claim parent number differs & 28 \\
\pat quotation adds figures found elsewhere, or has an ellipsis & 28 \\
\pat quoted figure lies just outside the span & 27 \\
\pat figure or unit from another cell or header, or added list number & 19 \\
\pat figure with a footnote marker attached (``\textsf{\scriptsize \$425,000.}'', Table~\ref{tab:cases}) & 10 \\
\pat quoted figure differs in the span or is absent from the window & 7 \\
\addlinespace[2pt]
\textbf{Polarity} & \textbf{42} \\
\pat watched word in text present on one side only & 24 \\
\pat watched word from an earlier clause, list lead-in, table header & 16 \\
\pat local edit of a watched word (``\textsf{\scriptsize may determine}'', Table~\ref{tab:cases}) & 2 \\
\addlinespace[2pt]
\textbf{Span} & \textbf{47} \\
\pat quotation omits text, with or without an ellipsis & 33 \\
\pat table overrun, footnote or page break, punctuation & 14 \\
\addlinespace[2pt]
\textbf{Boundary} & \textbf{14} \\
\pat next list item starts with a number; page marker & 14 \\
\midrule
\textbf{Total guard refusals} & \textbf{222} \\
\bottomrule
\end{tabular}
\end{table}

\textbf{Reader labels.} Two readers, domain experts with research backgrounds who are not authors, each labeled the
same 100 of the 805, drawn at random with a fixed seed. A card showed the
source type, the model's quotation, and the source with the stored span
highlighted and the differing words colored, plus up to 200 characters of
context on each side. It did not show the model, the score, or the
extracted fields. The readers were asked to work alone and to judge
whether the quotation says the same thing as the source at the
highlighted place: \emph{preserved}, \emph{changed}, or \emph{unclear}.
We fixed the analysis rule before they started.

After we resolved the readers' disagreements, 93 of the 100 were not judged meaning-changing: 90 preserved and 3 unclear, with 7 changed. The readers agreed on 83: 74 preserved, 7 changed, and 2 unclear (Cohen's $\kappa=0.48$, and 0.59 on the 89 that neither called unclear). One reader marked only these 7 as changed. The other marked 11 more (18). Neither count needs a ruling. One of us ruled on the 17 splits, seeing both readers' labels and notes: 16 preserved and 1 unclear. Four of these rulings match neither reader. For the count among the 805, the exact 95\% hypergeometric interval is 25--108 changed, or 42--138 with the unclear ones. For the 18, it is 92--212 (outside our analysis rule).

In all seven, the quotation leaves out text that the source has there: a
qualifier, list items, a clause, or a year column in two rows of one
table. In five, the stored span restores that text. In the other two, the span leaves it out too.
Whether the stored span states the fields is a G3 question.
Four of the seven score at least 0.90. Six are among the 47 sampled
repairs outside the group of 424, and one is among the 53 in it. This descriptive split suggests
starting review with the 381 outside that group. The readers also labeled all 70 with mixed token changes (10 are in the sample): 60 are preserved, 6 changed, and 4
unclear after our rulings (Section~\ref{sec:limits}).

\textbf{Planted edits.} We tested 3{,}619 variants: the 1{,}403
meaning-changing edits from Section~\ref{sec:langextract}, 1{,}847
cosmetic edits and 369 omissions of text between commas. Under \textsc{default}, verification grounds all
cosmetic edits and no meaning-changing edit. Repair at
0.65 or at a stricter 0.90 replaces only one of the 1{,}403, a scale swap (the 167 direction swaps are not a held-out
test, Section~\ref{sec:limits}).
Of the 369 omissions, two are already grounded. Repair substitutes source text
in 271 at 0.65 and in 249 at 0.90, so it can restore text the model left out.

\subsection{Throughput}
\label{sec:speed}

How fast is this? In one CPU process, \textsc{default} verification of all
33{,}372 Corpus B quotations takes 5.45~s (0.16~ms each, about 6{,}100
per second). \code{verify\_at} on the 32{,}251 certified offsets takes
2.89~s. Repair of the other 1{,}121 at threshold 0.65 takes 19.74~s (about
18~ms each). These are medians of five runs after one warm-up, without
input loading, on an Intel Core Ultra 7 265K. Longer sources cost more.
All 186{,}539 Corpus A quotations against their full MD\&A sections (197M
characters) take 416--435~s in one process. Of this time, 85\% goes to
the one-off normalization of each source, which is linear in its length.
Eight worker processes bring Corpus A down to 59~s. A certificate adds
about 0.6~KB per quotation, and the PROV export adds about 2~KB.

%% file: sections/06_repro.tex
\section{Reproducibility}
\label{sec:repro}

\textbf{Software.} \gtrex{} is open source under the MIT license at \url{https://github.com/orhung/gtrex} and on PyPI. The current release is 1.4.9. All results here, except those listed below, come from release 1.1.0 (verifier revision 7): with its wheel we re-verified Corpora A and B on Python 3.12.14 (Unicode 15.0.0), and Python 3.14.6 (Unicode 16.0.0) gives the same counts. The repair threshold is 0.65 unless 0.90 is stated. A 1.1.0 rerun of the Corpus C audit reproduced the counts we report. The Corpus D offset audit, Corpus E export audit, and Corpus A counts of unmarked joins and fields come from earlier runs (Sections~\ref{sec:b-quote}, \ref{sec:b-where}, \ref{sec:b-pipeline}, and~\ref{sec:b-beyond}).

\textbf{Data.} We release \gtrex{} only. The extraction outputs, model responses, and reader labels stay private. The sources are public: SEC EDGAR, CourtListener, the Harvard USPTO Patent Dataset, archived terms of service, and CC-News.

%% file: sections/07_limits.tex
\section{Limitations and Threats to Validity}
\label{sec:limits}

\textbf{Validation.} The reader estimate (Section~\ref{sec:repair-results}) rests on 100 substitutions from one corpus, one release, and one threshold. The readers agree moderately, one of us ruled on their splits, and the intervals cover sampling only. We did not run \code{calibrate} (Section~\ref{sec:audit}). The 100 come from 58 documents, and \code{calibrate}'s default rule refuses examples that share a document. All 100 score at least 0.65, so they give no evidence about lower thresholds. As readers saw neither fields nor claims, G3 and G4 are still unevaluated. The planted edits, the readings in Table~\ref{tab:cases}, and the refusal groups in Table~\ref{tab:refusals} are ours, and no reader judged the 222 refusals.

\textbf{Sources and samples.} We re-parsed Corpus A for verification. We
cannot show that the re-parse matches the text the models saw, so part of its
unlocated share and \textsc{strict}-to-\textsc{default} gap may be parser drift. The corpora are convenience samples,
and rates weight each quotation equally. We did not estimate variation across runs. Therefore, the rates do not rank models or domains. Corpus
B's cap of 12{,}000 characters per window understates repeated-text problems
in long documents.

\textbf{Repair guards.} The guards (Section~\ref{sec:repair}) encode a domain judgment. They use English number conventions and an English list of watched words. Therefore, they can miss spelled-out numbers, some negation scopes, and prefix negation. In three constructed examples outside the planted set, verification leaves all three unlocated, but repair at 0.90 still replaces the model's \q{direct} with the source's \q{indirect}, \q{unlimited} with \q{limited}, and \q{improbable} with \q{probable}. Antonyms outside the list can also pass, as one Corpus B repair shows. In a patent sentence, a battery is \q{discharged} when load is \q{greater than} the average, and \q{charged} when it is \q{smaller}. The model joined the start of the sentence to the charged half. The discharged half scored 0.93 and passed all four guards, so repair stored it. This span is verbatim source text, but it states the opposite case from the one the model extracted. The two readers split on this repair (one changed, one preserved), which is outside their random sample. One of us ruled it preserved. If it were ruled changed, the 70 with mixed token changes would be 59 preserved, 7 changed, and 4 unclear. Conversely, a watched word in an earlier clause or table header can block a valid repair. We added watched words after finding the direction flips of Section~\ref{sec:b-edits}, so the planted direction swaps are not a held-out test.

\textbf{LangExtract.} We examined one version and only its alignment step.
Release 1.7.1 (October 2026) leaves the alignment defaults unchanged.

\textbf{Data and ethics.} All sources are public documents, and the
quotations shown are short excerpts. Our labeling portal recorded each reader's
name, labels, label changes, notes, and timing. We do not release the labels.

%% file: sections/08_conclusion.tex
\section{Conclusion}

Of the same Corpus A quotations, 37.19\%, 76.41\%, and 80.58\% matched the re-parsed MD\&A at G1 under \textsc{strict}, \textsc{default}, and \textsc{permissive}. A grounding rate needs its level, policy, and counts by tightest tier. The Corpus C pipeline changed most of one model's quotations before storage. Corpus E exports lacked an evidence column.

Keep every raw attempt with the source the model saw, offsets, and run manifest. Audit exports for missing evidence. Verify containment (G1) and the stored location (G2) with \gtrex{}. After guarded repair, keep both wordings. In a random 100 of 805 real substitutions, two non-author readers independently judged 7 and 18 changed in meaning. Both marked the same 7, all omissions. In 5 of those 7, the stored span restored text the model had left out. We leave field and claim support unevaluated. Check fields and claims against the stored span.

\section*{Acknowledgment}
We thank Ziyi Yang and Yubin Kim for their contributions to this work.
Large language models are central to the empirical analysis and are
described in the sections that use their outputs. Models from Anthropic,
Google, and OpenAI also assisted with research design, coding,
and checks, and, along with the Finference Prose
model~\cite{gun2026prose}, helped draft and revise the text.